\pdfoutput=1
\documentclass[journal]{IEEEtran}

\usepackage{cite}
\usepackage{amsmath,amssymb,amsfonts}
\usepackage{algorithm}
\usepackage{algpseudocode}
\usepackage{graphicx}
\usepackage{booktabs}
\usepackage{multirow}
\usepackage{array}
\usepackage{xcolor}
\usepackage{url}
\usepackage{dblfloatfix}
\usepackage{placeins}
\usepackage{balance}
\usepackage[hidelinks]{hyperref}

\begin{document}

\title{GuardMem: A Risk-Aware Gated Long-Term Memory System for IoT Edge Agents}

\author{Pengfeng~Song and Yanan~Gao%
\thanks{This work was supported by the Zhejiang Provincial Higher Education Laboratory Work Research Project under Grant ZB202677. \emph{(Corresponding author: Pengfeng Song.)}}%
\thanks{P. Song and Y. Gao are with the School of Information and Intelligent Engineering, Zhejiang Wanli University, Ningbo 315100, China (e-mail: songpengfeng@zwu.edu.cn; gaoyanan@zwu.edu.cn).}%
\thanks{Code, controlled datasets, and evaluation artifacts are publicly available at \url{https://github.com/sungkites/GuardMem}.}%
\thanks{This work has been submitted to the IEEE for possible publication. Copyright may be transferred without notice, after which this version may no longer be accessible.}}

\markboth{Preprint}{Song and Gao: GuardMem: A Risk-Aware Gated Long-Term Memory System for IoT Edge Agents}

\maketitle

\begin{abstract}
Constrained by memory, Internet of Things (IoT) edge hubs and smart home gateways typically host a single 2B--4B small language model (SLM) process for both interactive queries and background memory maintenance. This setting faces three bottlenecks: compact models drop details and conflate permanent rules with temporary exceptions during free-form rewriting; cold utterances waste scarce idle compute while unguarded misclassifications corrupt downstream answers; and lightweight inference engines cannot be interrupted mid-prefill, causing background tasks to block bursty foreground queries. We present GuardMem, a risk-aware gated long-term memory system for IoT edge agents. Online writes append immutable raw logs and a hot buffer without model calls, while a bi-temporal state table tracks permanent replacement, temporary exceptions, coexisting facts, and tentative plans via raw-log pointers and merges scoped snapshots at read time. During idle cycles, GuardMem filters cold streams using causal mention frequency and write-time conflict priors, and gates state commits via per-model calibrated first-token log-probability margins. At the execution layer, dual-slot isolation and exact integer-token chunked prefill enable kernel-free foreground yielding with zero recomputation. Across 1.5B--3.8B quantized backbones, GuardMem outperforms lossy baselines on LongMemEval-S, improves semantic conflict accuracy by 20.7--27.6 percentage points over deterministic replacement, recalls 73.8\% of active conflicts at 25\% budget with 4.3\% cold pass-through, and reduces Jetson AGX Orin 30W foreground TTFT P95 to 637.1~ms (54.5\%--82.7\% lower than blocking baselines) within 1.33~GiB peak memory.
\end{abstract}


\section{Introduction}
\label{sec:intro}

Privacy-sensitive personal Internet of Things (IoT) hubs and smart home edge gateways increasingly host locally resident 2B--4B quantized small language models (SLMs) \cite{gijon2026voice,zhang2025edgeshard,rivkin2025aiot,song2024powerinfer,alizadeh2024flash,liu2024mobilellm,lin2024awq}. Beyond orchestrating domestic devices \cite{rivkin2025aiot}, such edge agents must track user schedules, dietary preferences, and device-automation rules over weeks or months of continuous interaction \cite{maharana2024locomo,wu2025longmemeval,uddin2026memora}. In everyday use, historical facts evolve in distinct ways. A new utterance may permanently revise a rule, such as shifting a weekday alarm from 7:00 to 8:00, or introduce a one-off exception due to a delayed flight after which the baseline resumes. Other utterances describe a separate household member's schedule, express an undecided intention, or record on Friday a correction that took effect on Monday. Maintaining such evolving state accurately over long horizons remains difficult for resource-constrained edge SLMs.

Most long-term agent memory systems are designed around cloud-scale large language models \cite{zhang2024survey}. Early frameworks extend context horizons via periodic reflection summaries, forgetting curves, or virtual-memory paging \cite{park2023generative,zhong2024memorybank,packer2023memgpt,kang2025memoryos}. Recent systems target cross-session fact evolution: Mem0 extracts and overwrites updated facts synchronously during dialogue \cite{chhikara2025mem0}, LightMem defers deep consolidation to offline sleep phases \cite{fang2026lightmem}, Zep uses a bi-temporal knowledge graph to separate event validity from ingestion time \cite{rasmussen2025zep}, TierMem separates summaries from raw logs with read-time provenance verification \cite{zhu2026tiermem}, MemStrata combines deterministic replacement with a bi-temporal ledger for single-valued facts \cite{yadav2026memstrata}, and Supersede fine-tunes models to narrow the memory-update gap \cite{patel2026supersede}. These designs assume high-capacity cloud models and separate compute pools for interactive serving and background consolidation.

Porting these architectures directly onto an edge node running a single quantized SLM process exposes three coupled bottlenecks. First is the rewriting and retrieval bottleneck of compact models. When 2B--4B quantized models perform free-form summarization or synchronous overwriting, they frequently drop exact dates, subject bindings, and negation clauses \cite{liu2024lost,xu2024conflicts}. Checking sparse summaries at read time and escalating to raw logs on demand triggers frequent second-pass retrievals, inflating online latency. Second is idle maintenance budget exhaustion and write-amplification risk. Daily logs contain abundant cold chatter that is never queried again, so indiscriminate verification wastes idle compute. Moreover, compact verifiers inevitably make classification errors; committing a misclassified temporary exception as a permanent replacement overwrites the default rule and propagates repeated errors across future queries \cite{kadavath2022mostly,geifman2019selectivenet}. Third is single-process inference blocking. Memory limits preclude hosting duplicate model weights on an edge gateway, forcing foreground queries and background maintenance to share one inference process \cite{kwon2023vllm,agrawal2024sarathi,wu2026fastserve}. Once a lightweight inference engine enters a multi-hundred-token prefill loop, it ignores external disconnect signals, allowing background verification to block bursty foreground requests.

\begin{figure*}[t]
\centering
\includegraphics[width=0.96\textwidth]{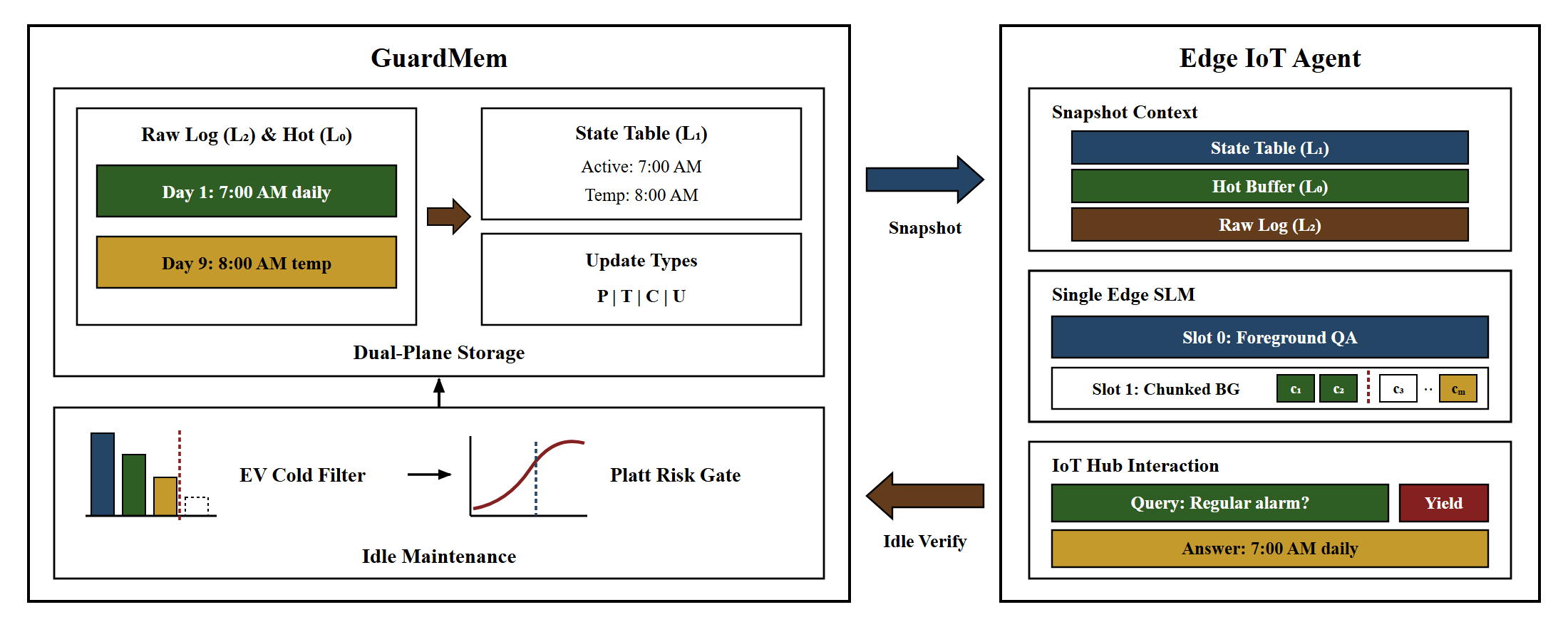}
\caption{Overall architecture of GuardMem. Left: dual-plane memory storage with idle causal cold-stream filtering and Platt-calibrated risk-gated state updates. Right: single-SLM edge IoT agent runtime combining scoped snapshot merging, dual-slot chunked prefill yielding, and real-time interaction.}
\label{fig:arch}
\end{figure*}

To address these edge deployment challenges, we design and implement GuardMem, a long-term memory system for IoT edge agents, as illustrated in Fig.~\ref{fig:arch}. The left panel depicts the dual-plane memory store and idle maintenance pipeline: online writes append immutable raw logs and a hot buffer without model calls, while idle cycles apply causal cold-stream filtering and Platt-calibrated risk gating to selectively update a bi-temporal state table. The right panel illustrates the single-process edge agent runtime, which merges multi-source scoped snapshots at read time and coordinates foreground question answering with background verification via dual-slot chunked yielding.

The main contributions of this work are summarized as follows:
\begin{enumerate}
  \item \textbf{Dual-Plane Bi-Temporal Storage and Mode-Free Scoped Snapshot Reading:} We decouple zero-model raw log appending from an upper bi-temporal state table that models permanent replacement, temporary exceptions, bidirectional coexistence, and uncertain intentions, merging snapshots at read time using only the query text and current date.
  \item \textbf{Causal Idle Cold-Stream Filtering and Model-Calibrated Risk Gating:} We prioritize candidate pairs using causal pre-arrival mention frequency, write-time conflict priors, and estimated verification cost, and map target class accuracies to backbone-specific first-token log-probability margin thresholds via two-parameter Platt calibration to suppress low-confidence miswrites.
  \item \textbf{Kernel-Free Single-Process Dual-Slot Exact-Token Chunked Yielding and Edge Validation:} We slice background prefill into exact integer-token prefix micro-chunks across isolated engine slots for zero-recomputation yielding on bursty foreground arrivals, and validate accuracy, token cost, and tail latency across 1.5B--3.8B quantized backbones, public and controlled benchmarks, and a 30W Jetson AGX Orin testbed.
\end{enumerate}

\section{Related Work}
\label{sec:related}

\subsection{Long-Term Agent Memory Organization and Hierarchical Retrieval}
Early work on long-term agent memory focused on extending effective context spans \cite{zhang2024survey}. Generative Agents and MemoryBank filter historical entries via periodic reflection summaries and forgetting curves \cite{park2023generative,zhong2024memorybank}, whereas MemGPT and MemoryOS adapt virtual-memory paging to manage external memory tiers \cite{packer2023memgpt,kang2025memoryos}. On the retrieval side, RAPTOR constructs recursive summary trees \cite{sarthi2024raptor}, HippoRAG performs graph traversal over extracted knowledge graphs \cite{gutierrez2024hipporag}, A-MEM dynamically maintains semantic tags and links at write time \cite{xu2025amem}, and Self-RAG and LLMLingua reduce reading overhead through self-reflective retrieval and prompt compression \cite{asai2024selfrag,jiang2023llmlingua}. These methods rely on strong long-context comprehension and rewriting capacity. Under 2B--4B quantized SLMs, free-form summaries drop dates and subject scopes, while concatenating long raw contexts suffers from positional degradation \cite{liu2024lost}. GuardMem therefore retains immutable raw logs as the evidence substrate and stores only validity intervals and sentence-level pointers in the state table.

\subsection{Cross-Session Fact Evolution, Temporal Modeling, and System Comparison}
With the release of LoCoMo, LongMemEval, and Memora, evaluation has shifted toward cross-session fact updates and selective forgetting \cite{maharana2024locomo,wu2025longmemeval,uddin2026memora,xu2024conflicts}. Mem0 extracts and overwrites entity facts online \cite{chhikara2025mem0}, LightMem combines lightweight online filtering with offline sleep consolidation \cite{fang2026lightmem}, Zep records event validity and ingestion time in a bi-temporal graph \cite{rasmussen2025zep}, and Supersede fine-tunes models to reduce update lag \cite{patel2026supersede}.

Among recent systems targeting fact evolution and evidence fidelity, TierMem \cite{zhu2026tiermem} and MemStrata \cite{yadav2026memstrata} represent two complementary directions; Table~\ref{tab:related} compares their core mechanisms against GuardMem. MemStrata eliminates stale-fact errors by applying deterministic replacement rules over a bi-temporal ledger for structured single-valued statements and falling back to similarity matching or LLM adjudication for unstructured text \cite{yadav2026memstrata}. However, single-valued replacement is ill-suited to personal dialogues containing temporary exceptions that revert upon expiry or tentative plans. TierMem separates a summary tier from raw provenance logs, checking evidence sufficiency at query time and escalating to raw logs with verified write-back when summaries are insufficient \cite{zhu2026tiermem}. Under 2B--3.8B edge SLMs, sparse summaries trigger frequent read-time escalations, raising online token and latency costs. In contrast, GuardMem preserves single-pass raw-grounded snapshot reading online, defers four-way semantic verification to idle cycles, gates high-risk commits using calibrated margin thresholds, and mitigates foreground-background contention via single-process chunked yielding.

\begin{table*}[t]
\centering
\caption{Comparison of Core Mechanisms Between GuardMem and Representative Tiered/Bi-Temporal Memory Systems}
\label{tab:related}
\scriptsize
\begin{tabular}{@{}>{\raggedright\arraybackslash}p{0.12\textwidth} >{\raggedright\arraybackslash}p{0.26\textwidth} >{\raggedright\arraybackslash}p{0.26\textwidth} >{\raggedright\arraybackslash}p{0.28\textwidth}@{}}
\toprule
Dimension & MemStrata \cite{yadav2026memstrata} & TierMem \cite{zhu2026tiermem} & GuardMem \\
\midrule
Primary Goal & Eliminate stale-fact retrieval errors & Prevent write-time summary evidence loss & Reliable single-SLM state evolution and low-latency co-serving \\
Storage Design & Bi-temporal fact ledger with raw fallback & Separated summary tier and raw provenance tier & Immutable raw log + bi-temporal state table + hot buffer \\
Update Mechanism & Single-value deterministic replacement and similarity/LLM fallback & Read-time sufficiency routing with verified write-back & Idle P/T/C/U four-way verification with causal budget ranking \\
Risk Control & Structured single-value rule boundaries & Read-time sufficiency check triggering escalation & Per-model two-parameter Platt calibration and asymmetric margin gating \\
Edge Preemption & Outside core scope & Outside core scope & Kernel-free single-process dual-slot exact-token chunked yielding \\
\bottomrule
\end{tabular}
\end{table*}

\subsection{SLM Uncertainty Calibration and Edge Single-Process Inference Scheduling}
When one edge SLM serves both interactive queries and state maintenance, background misclassifications persist in the state table and corrupt future answers. Selective prediction research shows that introducing a controlled abstention branch lowers high-severity errors under asymmetric costs \cite{geifman2019selectivenet}, and first-token log-probabilities generally offer sharper confidence discrimination than verbalized self-estimates \cite{kadavath2022mostly}. Meanwhile, log-structured storage principles \cite{oneil1996lsm} provide an immutable substrate supporting safe abstention.

On the deployment side, AWQ, MobileLLM, PowerInfer, and LLM in a Flash substantially reduce the memory footprint of local SLMs on consumer hardware \cite{song2024powerinfer,alizadeh2024flash,liu2024mobilellm,lin2024awq}. Edge IoT agent applications have also emerged, including autonomous LLM agents for smart home orchestration \cite{rivkin2025aiot}, voice-to-shell SLM assistants for IoT maintenance \cite{gijon2026voice}, and collaborative edge-sharded inference \cite{zhang2025edgeshard}. In cloud LLM serving, PagedAttention, vAttention, Sarathi-Serve chunked prefill, and FastServe iteration-level preemption establish mature scheduling abstractions \cite{kwon2023vllm,agrawal2024sarathi,wu2026fastserve,prabhu2025vattention}, but target multi-GPU clusters and require engine-kernel modifications. Lightweight edge inference servers ignore external TCP aborts once a monolithic prefill loop starts, leaving kernel-free coordination of single-process foreground-background contention an open systems problem.

\section{GuardMem Design}
\label{sec:method}

\subsection{Problem Formulation and Maintenance Cost Analysis}
\label{sec:formulation}
Constrained by edge memory capacity, a local node hosts a single quantized 2B--4B inference process $\mathcal{R}$. User utterances and device events are appended chronologically to an immutable log $\mathcal{V} = \{(t_i, u_i, c_i)\}$, where $t_i$ is the timestamp, $u_i$ is the subject or device source, and $c_i$ is the raw text.

When a newly arrived fragment $e_{\mathrm{new}}$ relates semantically to an earlier record $e_{\mathrm{old}}$, naive overwriting induces downstream conflicts. We classify each candidate pair $p = (e_{\mathrm{old}}, e_{\mathrm{new}})$ into four evolution types: permanent replacement ($P$), where the new rule supersedes the prior state from its effective date and closes the old interval; temporary exception ($T$), where the new record holds over a half-open window $[v_0, v_1)$ before the baseline resumes; coexisting fact ($C$), where parallel attributes or distinct subjects remain simultaneously valid; and uncertain plan ($U$), where tentative remarks leave existing state unchanged.

To ground idle candidate selection and post-verification state commits, we formulate a simplified cost-risk model. Let $C$ denote the compute cost of invoking $\mathcal{R}$ to verify pair $p$, $q$ be the probability that the predicted class $\hat{y}$ is correct, and $K$ be the expected number of future queries referencing this item ($K = 0$ denotes a cold record never queried again). Let $G$ denote the per-query gain of a correct state update and $L(\hat{y})$ denote the per-query penalty of an incorrect commit. Separating pre-verification dispatch from post-verification commit yields two decision criteria.

Before verification starts, $C$ is an avoidable incremental cost, giving the expected net utility:
\begin{equation}
\mathbb{E}[U(p)] = q K G - (1 - q) K L(\hat{y}) - C.
\label{eq:utility}
\end{equation}
Let $r$ be the ratio of cold records to active updates in the incoming stream. If a pre-verification filter recalls a fraction $\rho_a$ of active conflicts while admitting a fraction $\rho_c$ of cold records, and background verification carries comparable per-call cost to read-time verification, the breakeven reuse count at which idle verification matches read-time verification in total compute is
\begin{equation}
K^* = 1 + r \frac{\rho_c}{\rho_a}.
\label{eq:kstar}
\end{equation}
Since query counts are integers, the minimum breakeven reuse count is $\lceil K^* \rceil$. Equation~\eqref{eq:kstar} shows that while offloading verification to idle time reduces foreground wait even at $K = 1$, amortizing total compute in cold-dominated streams requires minimizing the filter ratio $\rho_c / \rho_a$.

Once verification finishes, $C$ is sunk regardless of whether the prediction is committed to the state table or abstained to the raw log. Taking abstention as the zero-gain baseline, committing an active item ($K \ge 1$) yields positive expected gain when $q G - (1 - q) L(\hat{y}) > 0$, giving the post-verification probability threshold:
\begin{equation}
q > \frac{L(\hat{y})}{G + L(\hat{y})}.
\label{eq:qbound}
\end{equation}
Because exact scalar values for $L(\hat{y})$ and $G$ are unavailable in open-ended dialogue, \eqref{eq:utility}--\eqref{eq:qbound} guide two structural principles. First, idle maintenance must filter cold streams prior to verification to reduce $K^*$. Second, misclassifying a temporary exception, coexisting fact, or tentative plan as permanent replacement $P$ prematurely closes an active default rule, making $L(P) > L(T), L(C)$ and requiring a stricter calibrated probability threshold for $P$. In deployment, we specify target calibrated accuracies per class and map them to backbone-specific margin thresholds via Platt calibration on a held-out validation set.

\subsection{Dual-Plane Bi-Temporal Storage and Scoped Snapshot Reading}
\label{sec:storage}
To prevent write-time rewriting loss, GuardMem organizes storage into a hot buffer $L_0$, an immutable raw log $L_2$, and a bi-temporal state table $L_1$. Incoming records are appended to $L_2$ with zero SLM calls while refreshing a lightweight hybrid retrieval index and $L_0$ in under 10~ms per entry. The hot buffer $L_0$ stages unverified recent evidence and candidate links without prematurely overwriting $L_1$.

Above $L_2$, each committed record in $L_1$ follows a bi-temporal 6-tuple $[s, a, y, [v_0, v_1), [r_0, r_1), \mathrm{ptr}]$, representing subject $s$, attribute $a$, evolution type $y \in \{P, T, C\}$, half-open valid-time interval $[v_0, v_1)$, half-open transaction-time interval $[r_0, r_1)$, and immutable pointer $\mathrm{ptr}$ to the raw sentence in $L_2$. For a confirmed permanent replacement $P$, the system closes the prior baseline's valid end at the new fact's effective date and records the new transaction start time, separating event effectiveness from late ingestion. For a temporary exception $T$, a deterministic regular-expression parser extracts $[v_0, v_1)$ from raw text, converting single-day or closed date ranges into next-day half-open endpoints; if relative colloquial dates or missing end bounds prevent deterministic parsing, the update is skipped and retained in $L_2$. For a coexisting fact $C$, both old and new entries remain independently active so queries targeting either subject retrieve complete evidence.

When a foreground query arrives, the unified interface $\mathrm{read\_snapshot}(x, t)$ merges context using only the query text $x$ and current date $t$, without benchmark labels or mode flags. It parses the target valid time $t_v$ and optional transaction cutoff $t_r$, then filters $L_1$ entries satisfying $r_0 \le t_r < r_1$ and $v_0 \le t_v < v_1$. Queries expressing historical aggregation, multi-event comparison, or recommendation intents open $L_2$ raw trajectories under the same Top-4 retrieval budget used by baselines to stay within compact-model context limits. Routine current-state queries combine confirmed $L_1$ records with unverified fresh evidence from $L_0$, preserving both immediate visibility and rule stability.

\subsection{Causal Budget Ranking and Model-Calibrated Risk Gating}
\label{sec:gating}
Following \eqref{eq:kstar} and \eqref{eq:qbound}, idle maintenance proceeds in three stages: causal pre-arrival ranking, cue-free contrastive verification, and model-calibrated risk gating. Within an idle budget $B$, candidate pairs are ranked by a strictly causal expected-value priority score:
\begin{equation}
S(p) = \frac{\log(1 + h(p)) \cdot (0.5 + \phi(p))}{\hat{c}(p)},
\label{eq:evscore}
\end{equation}
where $h(p)$ is the historical entity mention count accumulated strictly from logs arrived prior to the current timestamp, $\hat{c}(p)$ is the estimated verification token cost, and $\phi(p) \in [0, 1]$ is a zero-model write-time conflict prior combining stopword-filtered lexical overlap with numeric/temporal discrepancy indicators. The multiplicative form filters out both frequent non-conflicting chatter and one-off high-conflict cold records.

Selected pairs are verified by $\mathcal{R}$ using a cue-free 4-shot contrastive prompt with domain-disjoint demonstrations, outputting the predicted class label, pointer $\mathrm{ptr}$, and the top-two log-probability margin over $\{P, T, C, U\}$ at the first classification token:
\begin{equation}
\Delta z(p) = z_{(1)}(p) - z_{(2)}(p).
\label{eq:margin}
\end{equation}
Because log-probability sharpness varies across backbones, sharing one raw margin threshold yields inconsistent risk levels. We therefore fit a two-parameter Platt calibration curve $\hat{q}_m(\Delta z) = \sigma(a_m \Delta z + b_m)$ per backbone $m$ on an independent validation set and invert \eqref{eq:qbound} to obtain backbone-specific thresholds $\tau_{m,y} = [\mathrm{logit}(q^*(y)) - b_m] / a_m$. In controlled conflict evaluation, we evaluate both fixed global thresholds ($\tau_P = 1.5$, $\tau_T = \tau_C = 0.5$) and calibrated thresholds inverted from $q^*(P) = 0.90$ and $q^*(T, C) = 0.70$. On multi-turn session benchmarks (LongMemEval-S and Memora), where whole-session inputs produce flatter first-token distributions, a fixed session-closure threshold of $0.8$ is applied. Algorithm~\ref{alg:idle} summarizes the procedure.

\begin{algorithm}[t]
\caption{Idle Causal Budget Ranking and Calibrated Risk-Gated Maintenance}
\label{alg:idle}
\begin{algorithmic}[1]
\Require Candidate pairs $\mathcal{P}$, idle budget $B$, target bounds $q^*(P) > q^*(T, C)$, Platt parameters $(a_m, b_m)$, raw log $L_2$, state table $L_1$
\Ensure Updated bi-temporal state table $L_1$
\State Compute per-model thresholds $\tau_{m,y} \leftarrow [\mathrm{logit}(q^*(y)) - b_m] / a_m$
\For{each candidate pair $p = (e_{\mathrm{old}}, e_{\mathrm{new}}) \in \mathcal{P}$}
  \State Accumulate pre-arrival count $h(p)$, conflict prior $\phi(p)$, and cost $\hat{c}(p)$
  \State Compute causal priority $S(p)$ via \eqref{eq:evscore}
\EndFor
\State Select top-$B$ pairs by $S(p)$ into queue $\mathcal{Q}$; retain remainder in $L_2$
\For{each $p \in \mathcal{Q}$}
  \State Invoke $\mathcal{R}$ for cue-free 4-shot verification to obtain $\hat{y}$ and $\mathrm{ptr}$
  \State Compute first-token log-probability margin $\Delta z(p)$ via \eqref{eq:margin}
  \If{$\hat{y} \in \{P, T, C\}$ \textbf{and} $\Delta z(p) \ge \tau_{m,\hat{y}}$}
    \If{$\hat{y} = T$ and regex parser fails to extract $[v_0, v_1)$}
      \State Retain raw evidence in $L_2$
    \Else
      \State Update $L_1$ with 6-tuple bound to $\mathrm{ptr} \to L_2$ (keeping both subjects for $C$)
    \EndIf
  \Else
    \State Leave $L_1$ unchanged and retain raw records in $L_2$
  \EndIf
\EndFor
\State \Return $L_1$
\end{algorithmic}
\end{algorithm}

\subsection{Single-Process Exact-Token Chunked Prefill Yielding}
\label{sec:yielding}
Profiling the widely used edge inference server \texttt{llama-server} shows that client disconnect checks occur only between token-decoding steps; once a long prompt enters \texttt{prompt\_eval}, external TCP aborts are ignored until prefill completes. To mitigate single-process blocking without modifying C++ engine internals, GuardMem launches a single quantized server in dual-slot matched micro-batch mode (\texttt{-np 2}, \texttt{-b 512}, \texttt{-ub 512}), pinning Slot~0 to high-priority foreground queries and Slot~1 to low-priority background verification with isolated KV/recurrent states.

Before executing an $N$-token background verification prompt, the scheduler queries the server's \texttt{/tokenize} endpoint to obtain the exact token-ID sequence $W = (w_1, \dots, w_N)$ and partitions it into $M$ strictly increasing integer-token prefixes $c_1, \dots, c_M$ with $|c_k| = \mathrm{round}(k N / M)$. Slicing native token IDs avoids subword boundary drift caused by whitespace splitting. The first $M - 1$ chunks invoke the native endpoint with \texttt{n\_predict = 0}, \texttt{id\_slot = 1}, and \texttt{cache\_prompt = true}; only the final chunk $c_M$ sets \texttt{n\_predict = 16} to emit the label, pointer, and first-token log-probabilities. After each micro-chunk, the scheduler checks the foreground arrival flag $F$; if non-empty, background work yields the GPU immediately at the chunk boundary and resumes from $c_{k+1}$ once Slot~0 drains all queued foreground requests.

Because Slot~1 retains its cached KV and recurrent states across pauses, resumption incurs zero token recomputation. The additional foreground wait $T_b$ caused by an in-flight background prefill micro-chunk satisfies the approximate upper bound:
\begin{equation}
T_b \le \frac{T_p}{M},
\label{eq:chunk}
\end{equation}
where $T_p$ is the monolithic prefill duration. Two practical trade-offs govern $M$: the final chunk $c_M$ includes up to 16 decoding steps, slightly exceeding pure prefill chunk time if a foreground request arrives during $c_M$, and overly large $M$ amplifies per-chunk round-trip overhead and background drain time. Section~\ref{sec:orin} determines the operating knee empirically on edge hardware, and Algorithm~\ref{alg:yield} details the loop.

\begin{algorithm}[t]
\caption{Single-Process Dual-Slot Exact-Token Chunked Prefill Yielding}
\label{alg:yield}
\begin{algorithmic}[1]
\Require Background verification prompt $X$, chunk count $M$, foreground arrival flag $F$, shared single-process engine $\mathcal{R}$
\Ensure Verification class label, evidence pointer, and first-token log-probabilities
\State Encode $X$ via \texttt{/tokenize} into exact token sequence $W = (w_1, \dots, w_N)$
\State Build $M$ prefixes $c_k \leftarrow W[1 : \mathrm{round}(k N / M)]$ for $k = 1, \dots, M$
\State Initialize $k \leftarrow 1$
\While{$k \le M$}
  \If{$F$ is true}
    \State Yield GPU at chunk boundary while keeping Slot~1 KV/recurrent state resident
    \State Wait until Slot~0 drains all arrived foreground queries and clears $F$
  \EndIf
  \State Set $n \leftarrow 0$ if $k < M$ else $n \leftarrow 16$
  \State Submit $(\mathrm{prompt} = c_k, \mathrm{id\_slot} = 1, \mathrm{cache\_prompt} = \mathrm{true}, \mathrm{n\_predict} = n)$ to $\mathcal{R}$
  \State $k \leftarrow k + 1$
\EndWhile
\State \Return class label, pointer, and first-token log-probabilities from chunk $c_M$
\end{algorithmic}
\end{algorithm}

\section{Experimental Evaluation}
\label{sec:exp}

\subsection{Experimental Setup}
\label{sec:setup}
Offline algorithmic evaluation is performed on an NVIDIA A100-PCIE-40GB GPU using the hybrid linear-attention model Qwen3.5-2B \cite{qwen2026qwen35} and the dense Transformer Phi-4-mini-3.8B \cite{abouelenin2025phi4mini}. Edge hardware evaluation is performed on a Jetson AGX Orin 64GB locked to its 30W power envelope (\texttt{MODE\_30W}) using Qwen3.5-2B and dense Qwen2.5-1.5B \cite{qwen2024qwen25}. All edge backbones use \texttt{Q4\_K\_M} quantization, and non-abstention answers on public QA benchmarks are blind-judged by Gemma-3-12B-it \cite{gemma2025gemma3}. Benchmarks span LongMemEval-S \cite{wu2025longmemeval}, the external forgetting benchmark Memora Weekly \cite{uddin2026memora}, a cue-free controlled conflict suite (Orig-128 for Platt fitting and disjoint Hard-80 with 420 multi-paraphrase queries), and a 267-pair four-quadrant real-time stream accumulated over 30-day logs. Competing paradigms are reproduced under identical retrieval pools and single-SLM constraints, including SyncOverwrite \cite{chhikara2025mem0}, SleepCons \cite{fang2026lightmem}, TieredEsc \cite{zhu2026tiermem}, and MemStrata deterministic replacement \cite{yadav2026memstrata}. Table~\ref{tab:setup} summarizes the setup.

\begin{table}[t]
\centering
\caption{Summary of Hardware Platforms, Models, and Benchmarks}
\label{tab:setup}
\scriptsize
\begin{tabular}{@{}>{\raggedright\arraybackslash}p{0.22\columnwidth} >{\raggedright\arraybackslash}p{0.35\columnwidth} >{\raggedright\arraybackslash}p{0.35\columnwidth}@{}}
\toprule
Item & Specification & Evaluation Scope \\
\midrule
Offline Platform & NVIDIA A100-PCIE-40GB & Baseline comparison, OOS calibration, 420-Q ablation \\
Edge Platform & Jetson AGX Orin 64GB, \texttt{MODE\_30W} & Matched \texttt{-ub 512} tail latency, peak VmRSS, $M$ sweep \\
Edge Backbones & Qwen3.5-2B \cite{qwen2026qwen35}, Phi-4-mini \cite{abouelenin2025phi4mini}, Qwen2.5-1.5B \cite{qwen2024qwen25} & Hybrid Gated-DeltaNet and dense Transformer (\texttt{Q4\_K\_M}) \\
Blind Judge & Gemma-3-12B-it \cite{gemma2025gemma3} & Blind grading on LongMemEval-S and Memora \\
Public Multi-Task & LongMemEval-S, 6 disjoint classes, 180-Q \cite{wu2025longmemeval} & Seed-42 stratified sample (incl. 7 abstentions) \\
Conflict Suite & Orig-128 (fit) + Hard-80 (420 paraphrases) & Disjoint events, bidirectional $C$, late-correction probes \\
Real-Time Stream & Four-quadrant 267-pair stream (70\% cold) & 30-day cumulative counts, maintain-before-query \\
External Generalization & Memora Weekly, 10 personas, 150-Q \cite{uddin2026memora} & Frozen thresholds for retention vs. forgetting \\
\bottomrule
\end{tabular}
\end{table}

\subsection{Long-Term Multi-Task and Semantic Conflict Analysis}
\label{sec:lme}
\begin{figure*}[!t]
\centering
\includegraphics[width=0.92\textwidth]{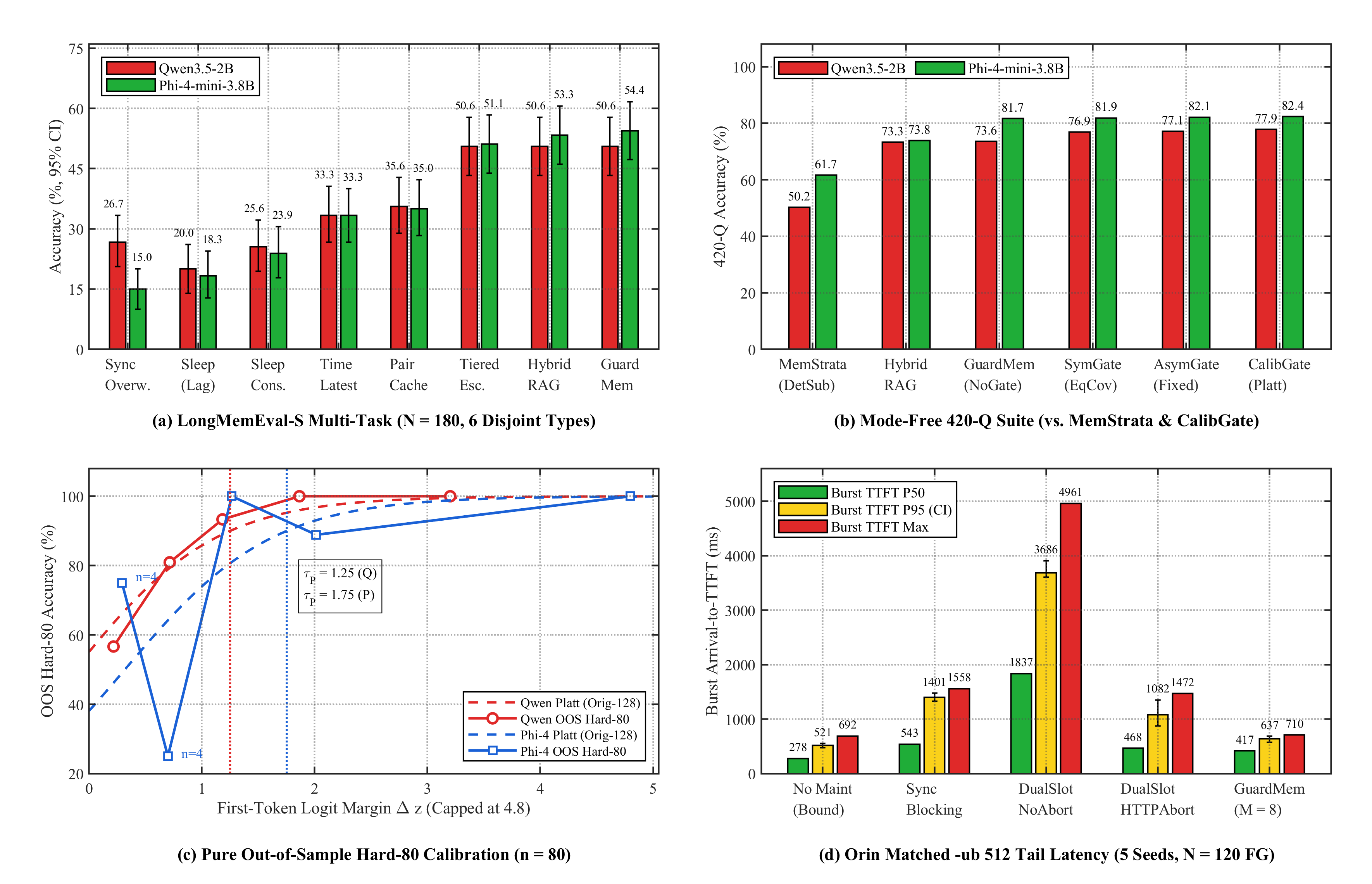}
\caption{Multi-task, semantic conflict ablation, out-of-sample calibration, and Orin tail latency results. (a)~LongMemEval-S six-class 180-Q accuracy across both backbones. (b)~Mode-free 420-Q accuracy comparing MemStrata and GuardMem gating variants. (c)~Out-of-sample Hard-80 Platt calibration curves and inverted thresholds. (d)~Jetson AGX Orin 30W matched \texttt{-ub 512} bursty TTFT P50/P95/Max latency.}
\label{fig:overview}
\end{figure*}

\begin{figure*}[!t]
\centering
\includegraphics[width=0.90\textwidth]{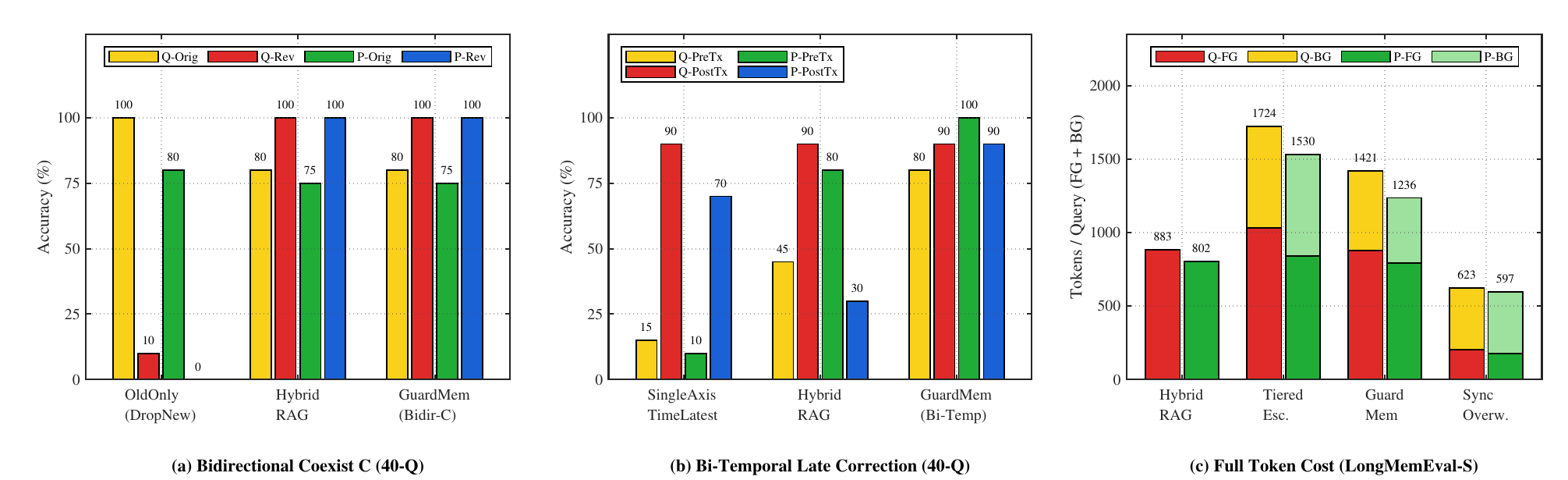}
\caption{Mechanism probes and full token accounting. (a)~Forward and reverse subject recall on 40 bidirectional $C$-class queries. (b)~Pre-record vs. post-record bi-temporal retrieval on 40 late-recorded corrections. (c)~Combined foreground and background input tokens per query on LongMemEval-S.}
\label{fig:mech}
\end{figure*}

Table~\ref{tab:lme}, Fig.~\ref{fig:overview}(a), and Fig.~\ref{fig:mech}(c) present accuracy and full token accounting on the 180-question six-class LongMemEval-S benchmark. Lossy rewriting baselines (SyncOverwrite and SleepCons) drop to 15.00\%--26.67\% across both backbones, trailing raw-preserving methods significantly (paired McNemar $p < 0.001$). Direct summarization and overwriting by compact SLMs discard fine-grained details, causing large fractions of answerable questions to collapse into abstentions. Backed by its immutable raw plane, GuardMem ranks first on Phi-4-mini (\textbf{54.44\%}) and ties HybridRAG on Qwen3.5-2B (\textbf{50.56\%}). As shown in Fig.~\ref{fig:mech}(c), GuardMem reduces combined foreground-plus-background input tokens to \textbf{1,421 / 1,236} per query compared with \textbf{1,724 / 1,530} for TieredEsc, while lowering online inference calls from 2.18--2.37 back to 1.00.

\begin{table*}[!t]
\centering
\caption{Six-Class Disjoint Comparison on LongMemEval-S (180 Questions, Accuracy in \% with 95\% Bootstrap CI)}
\label{tab:lme}
\scriptsize
\begin{tabular}{@{}lcccccccc@{}}
\toprule
Memory Strategy & Qwen All [CI] & Q-KU (78) & Q-Pref (30) & Q-Other4 (72) & Phi-4 All [CI] & P-KU (78) & P-Pref (30) & P-Other4 (72) \\
\midrule
SyncOverwrite \cite{chhikara2025mem0} & 26.67 [20.6, 33.3] & 44.9 & 10.0 & 13.9 & 15.00 [10.0, 20.0] & 30.8 & 3.3 & 2.8 \\
SleepCons (w/ Lag) \cite{fang2026lightmem} & 20.00 [13.9, 26.1] & 28.2 & 10.0 & 15.3 & 18.33 [12.8, 24.4] & 20.5 & 30.0 & 11.1 \\
SleepCons (Summary) \cite{fang2026lightmem} & 25.56 [19.4, 32.2] & 37.2 & 10.0 & 19.4 & 23.89 [17.8, 30.6] & 29.5 & 33.3 & 13.9 \\
TimeLatest & 33.33 [26.7, 40.6] & 61.5 & 16.7 & 9.7 & 33.33 [26.7, 40.0] & 62.8 & 13.3 & 9.7 \\
PairCache & 35.56 [28.9, 42.8] & 57.7 & 16.7 & 19.4 & 35.00 [28.3, 42.2] & 62.8 & 3.3 & 18.1 \\
TieredEsc \cite{zhu2026tiermem} & 50.56 [43.3, 57.8] & 61.5 & 26.7 & 48.6 & 51.11 [43.9, 58.3] & 68.0 & 36.7 & 38.9 \\
HybridRAG & 50.56 [43.3, 57.8] & 59.0 & 26.7 & 51.4 & 53.33 [46.1, 60.6] & 69.2 & 30.0 & 45.8 \\
\textbf{GuardMem} & \textbf{50.56 [43.3, 57.8]} & \textbf{60.3} & \textbf{23.3} & \textbf{51.4} & \textbf{54.44 [47.2, 61.7]} & \textbf{70.5} & \textbf{30.0} & \textbf{47.2} \\
\bottomrule
\multicolumn{9}{@{}p{0.96\textwidth}@{}}{\footnotesize Note: Other4 comprises disjoint SSU (20), SSA (16), MS (18), and TR (18). On SSU/SSA/MS/TR, GuardMem scores 85.0/50.0/38.9/27.8\% (Qwen) and 90.0/37.5/33.3/22.2\% (Phi-4); historical subset KU-Hist (15) is 40.0\% on both backbones. Paired save/harm vs. HybridRAG is Qwen $+1/-1$ ($p=1.000$) and Phi-4 $+3/-1$ ($p=0.625$).}
\end{tabular}
\end{table*}

Table~\ref{tab:ablation} and Fig.~\ref{fig:overview}(b) report component ablations and three-metric error decomposition on the mode-free 420-query multi-paraphrase conflict benchmark. Single-valued deterministic replacement (MemStrata) performs well on clean $P$ updates (87.5\% / 92.5\%) but overwrites baselines on temporary exceptions ($T$) and uncertain plans ($U$), dropping to 18.8\%--33.8\% and yielding only 50.24\% and 61.67\% overall. GuardMem outperforms MemStrata by \textbf{27.62} and \textbf{20.71} percentage points (20-event paired permutation $p \le 0.0003$). Component ablations separate two complementary effects: on higher-capacity Phi-4-mini, bi-temporal scoped reading drives most of the accuracy gain, reaching \textbf{82.38\%} with calibrated gating (event-level $p = 0.0004$). On capacity-limited Qwen3.5-2B, ungated commits induce 9 permanent overwrites and \textbf{32} extra errors relative to HybridRAG; adding calibrated risk gating eliminates wrong-commit errors (\textbf{41 $\to$ 0}), reduces extra damage to \textbf{6}, eliminates permanent overwrites, and lifts overall accuracy to \textbf{77.86\%}.

\begin{table*}[!t]
\centering
\caption{Mode-Free 420-Query Multi-Paraphrase Conflict Ablation and 320-Query Current-State Three-Metric Error Decomposition}
\label{tab:ablation}
\scriptsize
\begin{tabular}{@{}lcccccc@{}}
\toprule
Memory Strategy & Qwen 420-Q & Qwen P/T/U (\%) & Qwen Tot/WC/Ext & Phi-4 420-Q & Phi-4 P/T/U (\%) & Phi-4 Tot/WC/Ext \\
\midrule
MemStrata (DetSub) \cite{yadav2026memstrata} & 50.24\% & 87.5/18.8/27.5 & 176 / -- / -- & 61.67\% & 92.5/28.8/33.8 & 159 / -- / -- \\
HybridRAG (Raw Pair) & 73.33\% & 88.8/50.0/76.2 & 93 / -- / -- & 73.81\% & 87.5/51.2/60.0 & 108 / -- / -- \\
GuardMem (NoGate) & 73.57\% & 93.8/73.8/76.2 & 85 / 41 / 32 & 81.67\% & 93.8/85.0/60.0 & 75 / 13 / 11 \\
GuardMem (SymGate, EqCov) & 76.90\% & 92.5/75.0/76.2 & 74 / 3 / 6 & 81.90\% & 91.2/85.0/60.0 & 74 / 3 / 7 \\
GuardMem (Fixed AsymGate) & 77.14\% & 87.5/77.5/76.2 & 75 / 0 / 6 & 82.14\% & 91.2/85.0/60.0 & 73 / 5 / 7 \\
\textbf{GuardMem (CalibGate)} & \textbf{77.86\%} & 90.0/77.5/76.2 & \textbf{71 / 0 / 6} & \textbf{82.38\%} & 92.5/85.0/60.0 & \textbf{72 / 3 / 6} \\
\bottomrule
\multicolumn{7}{@{}p{0.96\textwidth}@{}}{\footnotesize Note: Tot/WC/Ext denote total errors over 320 current-state queries, errors on the wrong-commit subset, and net extra errors over HybridRAG. CalibGate commits 37.50\% (30/80) on Qwen and 63.75\% (51/80) on Phi-4, with zero permanent overwrites ($\mathrm{FP}_P = 0$) on both backbones.}
\end{tabular}
\end{table*}

The out-of-sample Hard-80 calibration curves in Fig.~\ref{fig:overview}(c) confirm monotonic risk ordering after Orig-128 Platt fitting, mapping target accuracies $q^*(P) = 0.90$ and $q^*(T, C) = 0.70$ via \eqref{eq:qbound} to $\tau_P = 1.25$, $\tau_{T,C} = 0.40$ on Qwen3.5-2B and $\tau_P = 1.75$, $\tau_{T,C} = 0.87$ on Phi-4-mini. Mechanism probes in Fig.~\ref{fig:mech}(a)--(b) isolate the effect of bidirectional coexistence and dual time axes: retaining both subjects restores reverse-subject recall on 40 $C$-class queries from 10.0\% and 0.0\% to \textbf{100.0\%} (overall \textbf{90.0\%} and \textbf{87.5\%}), while joint valid- and transaction-time filtering reaches \textbf{85.0\%} and \textbf{95.0\%} on 40 late-recorded corrections versus 52.5\% / 40.0\% for single-axis overwriting and 67.5\% / 55.0\% for HybridRAG.

\subsection{Real-Time Budget Scheduling and External Generalization Analysis}
\label{sec:stream}
\begin{figure*}[!t]
\centering
\includegraphics[width=0.92\textwidth]{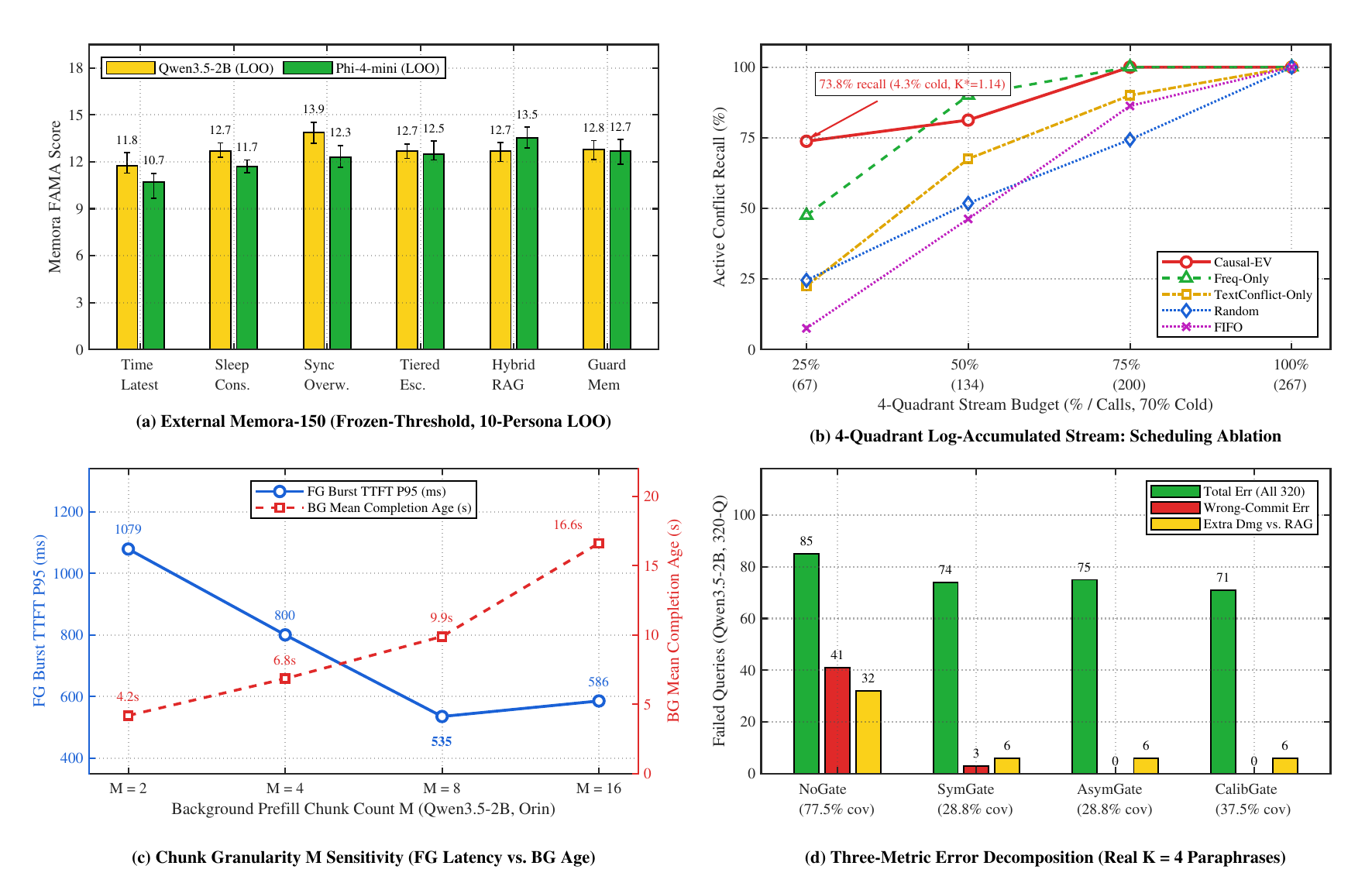}
\caption{External generalization, four-quadrant budget scheduling, chunk-granularity trade-off, and error decomposition. (a)~Memora-150 FAMA and leave-one-persona-out ranges under frozen thresholds. (b)~Causal-EV vs. single-feature ablation on the 267-pair real-time stream. (c)~Dual-axis chunk count $M$ trade-off on Orin. (d)~Three-metric error decomposition over 320 current-state queries on Qwen3.5-2B.}
\label{fig:sched}
\end{figure*}

Table~\ref{tab:stream} and Fig.~\ref{fig:sched}(b) compare scheduling policies on the 267-pair four-quadrant real-time stream (70.0\% cold). Under a tight 25\% budget (67 verifications), single-feature rankers are misled by adversarial quadrants: TextConflict-Only drops to \textbf{22.5\%} active recall due to high-conflict cold entries, Freq-Only stalls at \textbf{47.5\%} due to frequent non-conflicting chatter, and FIFO reaches only \textbf{7.5\%}. GuardMem Causal-EV couples pre-arrival frequency, conflict intensity, and estimated verification cost, raising active recall to \textbf{73.75\%} while capping cold pass-through at \textbf{4.28\%} and achieving the top 25\%-budget accuracy on both backbones (\textbf{77.14\%} and \textbf{80.48\%}). Substituting measured filter ratios into \eqref{eq:kstar} lowers the total-compute breakeven from $K^* = 3.34$ (ceiling 4) without filtering down to \textbf{$K^* = 1.14$ (ceiling 2)}.

\begin{table*}[!t]
\centering
\caption{Four-Quadrant 267-Pair Real-Time Stream Budget Scheduling Ablation, Cold Pass-Through, and Breakeven Reuse $K^*$}
\label{tab:stream}
\scriptsize
\begin{tabular}{@{}llccccc@{}}
\toprule
Budget / Calls & Ranking Policy & Active Recall $\rho_a$ & Cold Pass-Through $\rho_c$ & Exact $K^*$ ($\lceil K^* \rceil$) & Qwen 420-Q & Phi-4 420-Q \\
\midrule
25\% / 67 & FIFO & 7.5\% & 32.6\% & 11.17 (12) & 73.10\% & 74.05\% \\
25\% / 67 & Freq-Only & 47.5\% & 15.5\% & 1.76 (2) & 74.29\% & 79.76\% \\
25\% / 67 & TextConflict-Only & 22.5\% & 26.2\% & 3.72 (4) & 73.33\% & 75.00\% \\
25\% / 67 & \textbf{GuardMem Causal-EV} & \textbf{73.8\%} & \textbf{4.3\%} & \textbf{1.14 (2)} & \textbf{77.14\%} & \textbf{80.48\%} \\
\midrule
50\% / 134 & FIFO & 46.2\% & 51.9\% & 3.62 (4) & 75.71\% & 77.86\% \\
50\% / 134 & Freq-Only & 90.0\% & 33.2\% & 1.86 (2) & 77.14\% & 81.19\% \\
50\% / 134 & TextConflict-Only & 67.5\% & 42.8\% & 2.48 (3) & 76.43\% & 80.24\% \\
50\% / 134 & \textbf{GuardMem Causal-EV} & \textbf{81.2\%} & \textbf{36.9\%} & \textbf{2.06 (3)} & \textbf{77.38\%} & \textbf{81.19\%} \\
\midrule
75\% / 200 & FIFO & 86.2\% & 70.0\% & 2.90 (3) & 76.90\% & 82.14\% \\
75\% / 200 & Freq-Only & 100.0\% & 64.2\% & 2.50 (3) & 77.14\% & 82.14\% \\
75\% / 200 & TextConflict-Only & 90.0\% & 68.5\% & 2.78 (3) & 77.38\% & 82.14\% \\
75\% / 200 & \textbf{GuardMem Causal-EV} & \textbf{100.0\%} & \textbf{64.2\%} & \textbf{2.50 (3)} & \textbf{77.14\%} & \textbf{82.14\%} \\
\midrule
100\% / 267 & \textbf{GuardMem Causal-EV} & \textbf{100.0\%} & \textbf{100.0\%} & \textbf{3.34 (4)} & \textbf{77.14\%} & \textbf{82.14\%} \\
\bottomrule
\multicolumn{7}{@{}p{0.96\textwidth}@{}}{\footnotesize Note: Random scheduling (50-seed mean) achieves 24.5\%/51.8\%/74.3\% active recall at 25\%/50\%/75\% budgets. Total background-plus-online tokens at 25\% budget are $\approx$103k (Qwen) and $\approx$83k (Phi-4).}
\end{tabular}
\end{table*}

Fig.~\ref{fig:sched}(a) evaluates cross-domain generalization on Memora Weekly (10 personas, 150 questions) with frozen gating thresholds. Across both backbones, GuardMem surpasses TieredEsc, SleepCons, and TimeLatest in FAMA while avoiding 75.3\%--86.7\% of online escalations. On Phi-4-mini, GuardMem (FAMA 12.70) slightly trails HybridRAG (13.53) because coarse session-level closure can prematurely close unfinished items inside multi-item checklists, indicating the need for finer clause-level pointers in compound sessions.

\subsection{Edge Single-Process Latency and Chunk-Granularity Analysis}
\label{sec:orin}
Table~\ref{tab:orin} and Fig.~\ref{fig:overview}(d) present bursty tail latency and memory footprint on the 30W Jetson AGX Orin platform under matched micro-batching (\texttt{-b 512}, \texttt{-ub 512}, \texttt{--cache-ram 0}). On Qwen3.5-2B (5 seeds), GuardMem ($M = 8$) lowers foreground TTFT P95 to \textbf{637.1~ms} and Max to \textbf{710.0~ms}, reducing P95 by \textbf{54.5\%} vs. Sync-Blocking (1,401.3~ms), \textbf{82.7\%} vs. DualSlot-NoAbort (3,686.1~ms), and \textbf{41.1\%} vs. DualSlot-HTTPAbort (1,081.8~ms), with non-overlapping 95\% confidence intervals. On dense Qwen2.5-1.5B, DualSlot-NoAbort inflates P95 to 4,411.9~ms, whereas GuardMem maintains \textbf{1,812.1~ms}, adding only \textbf{+33.1~ms} over the no-maintenance lower bound (1,778.9~ms). Continuous peak single-process VmRSS stays within \textbf{0.74--1.33~GiB} (760.0--1,357.7~MiB), fitting 4GB--8GB edge gateways, while trading background completion latency up to \textbf{9.58~s} and \textbf{8.62~s}.

\begin{table*}[!t]
\centering
\caption{Jetson AGX Orin 30W Matched Micro-Batch ({\normalfont\ttfamily -ub 512}) Bursty Tail Latency, Background Completion Time, and Peak Memory}
\label{tab:orin}
\scriptsize
\begin{tabular}{@{}lcccccc@{}}
\toprule
Backbone $|$ Single-Process Policy & TTFT P50 & TTFT P95 [95\% CI] & TTFT Max & Wall P95 & BG Mean/Max (s) & Peak VmRSS (MiB) \\
\midrule
Qwen3.5-2B $|$ No-Maint (Lower Bound) & 278.0 & 520.8 [474, 553] & 692.2 & 767.5 & -- & 1042.9 \\
Qwen3.5-2B $|$ Sync-Blocking & 542.6 & 1401.3 [1332, 1476] & 1558.2 & 1648.0 & 2.59 / 4.64 & 1066.3 \\
Qwen3.5-2B $|$ DualSlot-NoAbort & 1837.5 & 3686.1 [3609, 3908] & 4961.4 & 4164.7 & 1.35 / 1.48 & 1345.2 \\
Qwen3.5-2B $|$ DualSlot-HTTPAbort & 468.4 & 1081.8 [874, 1352] & 1471.9 & 1330.7 & 4.12 / 6.86 & 1126.8 \\
\textbf{Qwen3.5-2B $|$ GuardMem ($M{=}8$)} & \textbf{417.2} & \textbf{637.1 [574, 689]} & \textbf{710.0} & \textbf{883.6} & 9.58 / 12.28 & 1357.7 \\
\midrule
Qwen2.5-1.5B $|$ No-Maint (Lower Bound) & 880.4 & 1778.9 [1668, 1889] & 1977.9 & 2349.2 & -- & 736.6 \\
Qwen2.5-1.5B $|$ Sync-Blocking & 1105.3 & 2036.8 [1856, 2280] & 2335.1 & 2611.8 & 4.29 / 8.83 & 745.9 \\
Qwen2.5-1.5B $|$ DualSlot-NoAbort & 2506.9 & 4411.9 [4013, 4689] & 4851.3 & 5062.7 & 0.80 / 0.84 & 759.8 \\
\textbf{Qwen2.5-1.5B $|$ GuardMem ($M{=}8$)} & \textbf{947.1} & \textbf{1812.1 [1716, 1921]} & \textbf{2073.3} & \textbf{2387.1} & 8.62 / 12.93 & 760.0 \\
\bottomrule
\multicolumn{7}{@{}p{0.96\textwidth}@{}}{\footnotesize Note: Latencies in ms with cross-request cache disabled. Qwen3.5-2B uses 5 seeds (120 foreground, 50 background); Qwen2.5-1.5B uses 3 seeds (72 foreground, 30 background).}
\end{tabular}
\end{table*}

Fig.~\ref{fig:sched}(c) quantifies the granularity trade-off across $M \in \{2, 4, 8, 16\}$ on Qwen3.5-2B. Increasing $M$ from 2 to 4 and 8 lowers foreground TTFT P95 from \textbf{1,078.9~ms} to \textbf{800.3~ms} and \textbf{535.3~ms} with zero token recomputation across all settings. Further splitting to $M = 16$ causes per-chunk scheduling overhead to outweigh slicing gains, rebounding P95 to \textbf{585.8~ms} while extending mean background drain time to \textbf{16.6~s} and raising peak memory to \textbf{1,667.6~MiB}, establishing $M = 8$ as the latency-resource knee.

\section{Discussion and Limitations}
\label{sec:discussion}
State-pointer granularity and temporal-expression parsing jointly define the applicability boundary of bi-temporal updates. For atomic rule changes, session-level interval closure isolates obsolete states accurately. In compound sessions containing multiple parallel checklist items, however, session-level closure can inadvertently close unfinished items within the same turn. Refining raw-log pointers to clause or event micro-spans, paired with lightweight relative-time normalization for informal periodic expressions, can broaden coverage for $T$-class exceptions and multi-item lists without reintroducing lossy summarization.

The gain profile of risk gating varies with backbone capacity. As shown in Table~\ref{tab:ablation}, higher-capacity SLMs (Phi-4-mini) derive most accuracy gains from bi-temporal scoped retrieval, with gating acting primarily as a boundary safeguard. On capacity-limited models (Qwen3.5-2B), calibrated gating suppresses permanent overwrites to zero by abstaining on low-confidence writes, establishing an explicit trade-off between commit coverage and state consistency. Moreover, because quantized inference exhibits minor floating-point reduction differences across micro-batch chunk sizes, fitting Platt parameters directly under the deployed chunk count ($M = 8$) keeps gate thresholds aligned with runtime logits.

At the edge deployment level, dual-slot chunked yielding trades a few seconds of background drain latency for bounded foreground tail latency, matching line-powered smart home gateways and 30W edge hubs. Extending idle maintenance to battery-powered or thermally constrained wearable and handheld devices requires coupling trigger policies with remaining battery, thermal throttling, and charging status. In multi-device personal IoT environments, incremental cross-node synchronization of bi-temporal state tables while keeping raw interaction logs strictly on-device remains an open direction for future investigation.

\section{Conclusion}
\label{sec:conclusion}
This paper presented GuardMem, a risk-aware gated long-term memory system for single-SLM IoT edge nodes. GuardMem decouples immutable raw interaction logs from a bi-temporal state table, eliminates language model calls during online ingestion, and merges scoped snapshots by valid time, transaction time, and subject scope at read time. During idle windows, it filters cold streams using pre-arrival mention frequency, write-time conflict priors, and verification cost, then applies asymmetric risk gating via per-model Platt-calibrated first-token log-probability margins. At the execution layer, dual-slot isolation and exact integer-token chunked prefill enable low-overhead foreground preemption without modifying engine internals.

Evaluations across 1.5B--3.8B quantized models and a 30W Jetson AGX Orin testbed demonstrate that GuardMem significantly outperforms lossy summarization and overwriting baselines on LongMemEval-S, improves multi-paraphrase semantic conflict accuracy by 20.71 to 27.62 percentage points over deterministic replacement with zero permanent overwrites, reduces the 70\%-cold compute breakeven from 4 to 2 queries, and cuts Orin foreground TTFT P95 latency by 41.1\% to 82.7\% within 0.74--1.33~GiB single-process memory. Future work will address clause-level state pointers, power-aware maintenance scheduling, and privacy-preserving cross-device state synchronization.


\FloatBarrier
\balance

\end{document}